\documentclass[conference]{IEEEtran}
\IEEEoverridecommandlockouts

\usepackage{cite}
\usepackage{amsmath,amssymb}
\usepackage{pifont}
\usepackage{graphicx}
\usepackage{xcolor}
\usepackage{colortbl}
\usepackage{multirow}
\usepackage{eso-pic}
\AddToShipoutPictureBG*{\AtPageLowerLeft{\raisebox{0.42in}{\makebox[\paperwidth]{\parbox{\textwidth}{\centering\fontsize{7}{8}\selectfont \copyright~2027 IEEE. Personal use of this material is permitted. Permission from IEEE must be obtained for all other uses, in any current or future media, including reprinting/republishing this material for advertising or promotional purposes, creating new collective works, for resale or redistribution to servers or lists, or reuse of any copyrighted component of this work in other works.}}}}}
\begin{document}

\title{Low-Rank Recurrent Spiking Encoder for Implantable Speech Brain-Computer Interfaces

\thanks{This work was partly supported by the Institute of Information \& Communications Technology Planning \& Evaluation (IITP) grant funded by the Korea government (MSIT) (No. RS-2019-II190079, Artificial Intelligence Graduate School Program (Korea University)) and the National Research Foundation of Korea (NRF) grant funded by the Korea government (MSIT) (No. RS-2026-25608054, Development of Agentic Brain-To-Speech Technology Based on a Neural Foundation Model).}
}

\author{\IEEEauthorblockN{Eunyeong Ko}
\IEEEauthorblockA{\textit{Dept. of Artificial Intelligence} \\
\textit{Korea University}\\
Seoul, Republic of Korea \\
eunyeong\_ko@korea.ac.kr}
\and
\IEEEauthorblockN{Ha-Na Jo}
\IEEEauthorblockA{\textit{Dept. of Artificial Intelligence} \\
\textit{Korea University}\\
Seoul, Republic of Korea \\
hn\_jo@korea.ac.kr}
\and
\IEEEauthorblockN{Seung-Han Kim}
\IEEEauthorblockA{\textit{Dept. of Artificial Intelligence} \\
\textit{Korea University} \\
Seoul, Republic of Korea \\
s\_h\_kim@korea.ac.kr} \\
}
\maketitle

\begin{abstract}
Fully implantable speech brain-computer interfaces require a neural encoder that runs within a tight power budget, while the most accurate intracortical speech decoders rely on dense recurrent networks. This study proposes a spiking neural network encoder for implantable speech decoding that combines a low-rank input layer with recurrent spiking connections. In a spiking encoder with the standard patched input, almost all of the energy comes from the dense input projection rather than from the spiking computation. The low-rank input layer reduces the encoder energy eightfold, and the recurrent spiking connections supply the temporal context that a feedforward layer lacks and stabilize training across seeds. On the Brain-to-Text '25 baseline pipeline with language model rescoring, the proposed encoder reaches a word error rate of 10.11~\% at 23 times less energy than the baseline recurrent encoder. With 3-bit weights, the precision of low-power synaptic storage, it degrades about three times less than a recurrent encoder of comparable energy, in both phoneme and word error rate, and becomes the more accurate of the two. The difference arises mainly in the layers after the shared down-projection, where the spiking encoder propagates binary spikes rather than a continuous hidden state. Spiking encoders therefore become attractive once the weight precision of an implant is taken into account, rather than the operation count alone.
\end{abstract}


\section{INTRODUCTION}

\begin{figure*}[t]
  \centering
  \includegraphics[width=\textwidth]{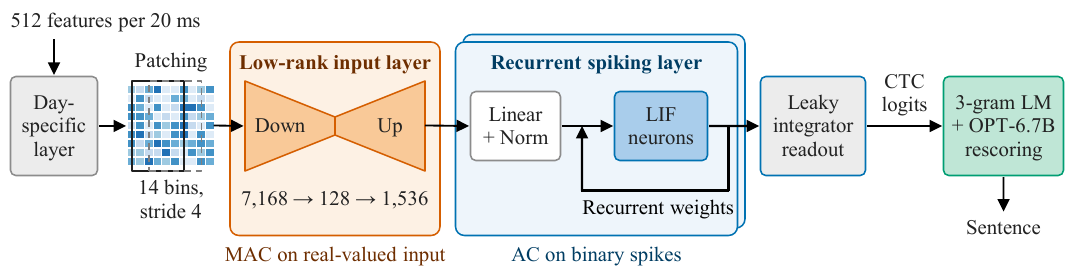}
  \caption{Decoding pipeline with the proposed encoder. The stacked boxes denote two recurrent spiking layers, in which the spikes of the previous frame return to the LIF neurons through recurrent weights. In the first spiking layer, the low-rank input layer replaces the linear projection. The encoder spans from the low-rank input layer to the readout, and the language models decode its CTC logits into a sentence.}
  \label{fig:arch}
\end{figure*}

Intracortical speech brain-computer interfaces (BCIs) decode attempted speech from cortical activity into text, sound or avatar movements~\cite{moses2021neuroprosthesis, metzger2023high, wairagkar2025instantaneous}. For individuals who have lost speech to paralysis, these interfaces reach word error rates (WERs) as low as a few percent~\cite{card2024accurate}. Non-invasive approaches, in contrast, decode only a few imagined words~\cite{lee2021decoding, lee2023voicereconstruction}. Intracortical systems map binned spiking features to phoneme probabilities with a multi-layer gated recurrent unit (GRU) network and form words with an $n$-gram language model (LM) and a large LM~\cite{willett2023high, card2024accurate}. A speech synthesizer can then voice the decoded sentence with a controllable emotional style and intensity, even for unseen speakers~\cite{cho2024emosphere, cho2025emosphereplus}.

A fully implanted speech BCI requires a neural encoder that is both accurate and computationally cheap. Current decoders run on external computers, whereas an implanted device faces strict limits on heat, battery life and wireless bandwidth~\cite{simeral2021home}. A practical design therefore runs the phoneme encoder on the implant and the LM and speech synthesis outside, and that encoder has to fit the arithmetic and the synaptic storage of a low-power chip~\cite{lee2025hierspeechpp, kim2021fregan, hueber2024benchmarking}. Neuromorphic processors also store only a few bits per synapse, so the weight precision an encoder tolerates is as much a design constraint as its arithmetic~\cite{davies2018loihi}.

Spiking neural networks (SNNs) are a candidate for such encoders, because sparse binary activity turns most synaptic multiply-accumulates (MACs) into accumulates (ACs)~\cite{roy2019towards}. Most intracortical SNN decoders target motor tasks, notably the NeuroBench primate reaching benchmark~\cite{hueber2024benchmarking, yik2025neurobench}. A feedforward leaky integrate-and-fire (LIF) layer holds only a short membrane memory, and recurrent spiking connections extend this context with sparse spike-driven operations~\cite{bellec2018long}. However, an SNN encoder for intracortical speech receives a high-dimensional real-valued input, so its first layer keeps a dense cost that spike sparsity does not reduce. Factoring that layer through a low-rank bottleneck reduces such a cost.

In this study, we make three contributions. First, we propose an SNN encoder for implantable speech BCIs, in which a low-rank input layer reduces the dense cost of the real-valued interface and recurrent spiking connections supply the temporal context. With a 3-gram LM and Open Pre-trained Transformer (OPT) rescoring, it reaches 10.11~\% WER at 23 times less energy than the baseline GRU~\cite{zhang2022opt}. Second, we show that this encoder withstands the low weight precision of implantable hardware. With 3-bit weights its phoneme error rate (PER) and WER rise about three times less than those of a recurrent encoder of comparable energy, and it becomes the more accurate of the two. Third, we show that the energy of a spiking encoder for intracortical speech is set by its real-valued input layer rather than by spiking computation.

\section{METHODS}

\subsection{Dataset and Preprocessing}
We use the Brain-to-Text '25 dataset, whose only participant, T15, has amyotrophic lateral sclerosis~\cite{card2024accurate}. Four microelectrode arrays with 256 electrodes are implanted in the left ventral precentral gyrus, and the recordings span 45 sessions. Each electrode provides threshold crossings and spike-band power in 20~ms bins, which gives 512 features per bin. We use the provided partitions, and the validation partition contains 1,426 sentences with 9,445 words from 41 sessions.

We keep every stage of the baseline pipeline except the encoder, as illustrated in Fig.~\ref{fig:arch}. A day-specific input layer maps the 512 features of each session to a shared space, and temporal patching then concatenates 14 consecutive bins in a sliding window with a stride of 4 bins, so that each 7,168-dimensional patch covers 280~ms and the encoder produces one output frame every 80~ms~\cite{zhao2020diagnosis}. The encoder maps each patch to phoneme probabilities, and connectionist temporal classification (CTC) trains it without an alignment between neural activity and phonemes at the frame level~\cite{graves2006connectionist}. CTC adds a blank label for frames without a phoneme and sums the probabilities of all alignments that yield the target sequence. At inference, the baseline 3-gram LM forms candidate sentences from the CTC outputs, and OPT-6.7B rescores them, after which a speech synthesizer could voice the sentence~\cite{zhang2022opt, lee2022hierspeech}.

\subsection{Spiking Encoder}
\subsubsection{Architecture}
Each layer applies a linear projection, layer normalization and an LIF neuron with time constant $\tau = 2$, trained with an arctangent surrogate gradient~\cite{neftci2019surrogate}. The encoder takes the real-valued patch without spike encoding, so its first layer computes MACs and all later layers receive spikes. A non-spiking leaky integrator reads out the CTC logits. The main model has two layers of $H = 1536$ units, trained by backpropagation through time in SpikingJelly~\cite{fang2023spikingjelly}.

\subsubsection{Recurrent Spiking Layer}
To extend the context beyond the 280~ms patch and the membrane memory without a real-valued state, each spiking layer adds its own spikes from the previous frame, weighted by an $H \times H$ recurrent matrix without bias, to the input current from the layer below~\cite{bellec2018long}. This current drives the LIF membrane update with the same $\tau$ and a hard reset. Because the recurrent input is binary, its cost is $\rho H^2$ AC per frame, where $\rho$ denotes the measured firing rate of the layer. The recurrent weight is initialized with a standard deviation of $H^{-1/2}$.

\subsubsection{Low-Rank Input Layer}
The standard first layer densely projects a flattened patch of $P = 14$ time bins and $C = 512$ channels to $H$ units. This costs $P \times C \times H$ MACs per frame, i.e., 11.0M for $H = 1536$. We replace this dense weight with a down-projection to a bottleneck of rank $r$, followed by an up-projection to $H$ units, with no nonlinearity in between, a linear dimensionality reduction~\cite{lee2006gesture}. The layer is thus a rank-$r$ approximation of the dense weight and costs $(P \times C + H) \times r$ MACs per frame, i.e., 1.11M for $r = 128$, a $9.9\times$ reduction.

\begin{table}[t]
  \caption{Encoder accuracy and cost on the validation set.}
  \label{tab:main}
  \centering
  \footnotesize
  \setlength{\tabcolsep}{3.4pt}
  \begin{tabular}{llcccccc}
    \hline
    Model & Size & Input & Rec. & Energy~$\downarrow$ & Params~$\downarrow$ & PER~$\downarrow$ & WER~$\downarrow$ \\
     & & & & ($\mu$J) & (M) & (\%) & (\%) \\
    \hline
    \multicolumn{8}{l}{\textit{GRU encoders}} \\
    \multirow{2}{*}{GRU} & $5 \times 768$ & Std. & {\ding{55}} & 149.5 & 32.5 & 10.20 & 7.13 \\
     & $3 \times 128$ & LR & {\ding{55}} & 5.6 & 1.2 & 15.24 & 9.19 \\
    \hline
    \multicolumn{8}{l}{\textit{Spiking encoders}} \\
    \multirow{4}{*}{SNN} & \multirow{4}{*}{$2 \times 1536$} & \multirow{2}{*}{Std.} & {\ding{55}} & 51.2 & 13.4 & 22.98 & 12.07 \\
     & & & \checkmark & 52.1 & 18.2 & 18.72 & 11.47 \\
     & & \multirow{2}{*}{LR} & {\ding{55}} & 5.6 & 3.5 & 28.13$^{\dagger}$ & 22.59$^{\dagger}$ \\
     & & & \cellcolor{black!8}\checkmark & \cellcolor{black!8}6.5 & \cellcolor{black!8}8.3 & \cellcolor{black!8}17.70 & \cellcolor{black!8}10.11 \\
    \hline
  \end{tabular}\\[3pt]
    \parbox{\columnwidth}{\footnotesize Size, layers $\times$ units per layer. Input, standard (Std.) or low-rank of rank 128 (LR). Rec., recurrent spiking connections. Energy per 80~ms frame. The shaded row is the proposed encoder. $^{\dagger}$One seed stays at 39.12~\% PER and 43.83~\% WER, and the two converged seeds average 22.64~\% and 11.97~\%.}
\vspace{-6pt}
\end{table}

\subsection{Recurrent Encoder Baselines}
All GRUs follow the architecture of the baseline, in which stacked GRU layers process the patches and a linear layer reads out the CTC logits, and we denote $L$ layers of $H$ units by $L \times H$. The baseline GRU is the $5 \times 768$ checkpoint released with the benchmark and trained for 120,000 steps. The low-rank input layer also applies to GRUs, so a $3 \times 128$ GRU that receives the rank-128 down-projection directly serves as a reference of comparable energy, at 5.6~$\mu$J per frame.

\begin{figure}[t]
  \centering
  \includegraphics[width=\columnwidth]{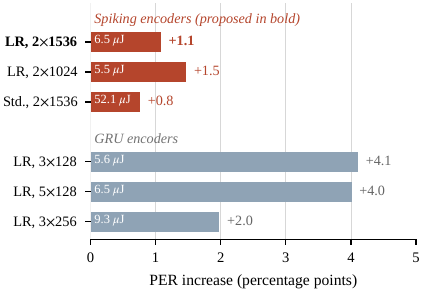}
  \caption{PER increase over the 32-bit model with 3-bit weights and 8-bit states. Each encoder is labeled by its input layer and by layers $\times$ units per layer, with its energy per frame inside the bar. Values are means of three seeds, except the $5 \times 128$ and $3 \times 256$ GRUs.}
  \label{fig:quant}
\vspace{-6pt}
\end{figure}

\subsection{Training and Evaluation}
\subsubsection{Training Protocol}
All encoders follow the baseline recipe, which uses AdamW, a cosine schedule, CTC loss, batches of 64 drawn from four days and the baseline augmentation, for 30,000 steps.
GRUs use the baseline weight decay of 0.001, and SNNs use 0.005, chosen by a sweep~\cite{yu2019weighted}. Design choices are screened with 5,000 step runs under decision rules fixed in advance and confirmed with 30,000 step runs over three seeds, and the rank $r$ is the smallest value whose 5,000 step PER lies within one point of the standard input.

\subsubsection{Metrics and Operation Counting}
PER denotes the greedy CTC phoneme error rate on the validation partition, and WER is computed with the 3-gram LM and OPT rescoring on the same sentences. Encoder operations are counted per 80~ms frame. Real-valued products count as MAC, and spike-input products, including recurrent ones, count as AC scaled by per-layer firing rates. Normalization and LIF updates count as MAC for every neuron.
Energy is estimated for 32-bit floating-point operations in a 45~nm process, with 4.6~pJ per MAC and 0.9~pJ per AC~\cite{horowitz20141}. Energy and parameters exclude the day-specific layer, which adds 1.2~$\mu$J per frame to every encoder.

\subsubsection{Low-Precision Evaluation}
Trained encoders are evaluated without retraining under post-training quantization of the encoder weights to 8, 6, 4, 3 and 2 bits~\cite{jacob2018quantization}. The quantizer is symmetric and uniform, with one scale per output channel set by the largest absolute weight of that channel, and the day-specific layer, biases and normalization stay in full precision. The states are held at 8 bits, which covers the GRU hidden states and gate outputs and the SNN membrane potentials.

\section{RESULTS AND DISCUSSION}

\subsection{Spiking Encoder Design}
Recurrent spiking connections lower the PER by more than four percentage points at either input layer, as Table~\ref{tab:main} lists.
A patch covers 280~ms and the membrane memory decays within a few frames, so a feedforward stack carries almost nothing between frames, and the recurrent term restores that state without a real-valued variable. 
It also stabilizes the low-rank input, whose recurrent seeds lie within 0.07 percentage points of each other. The added cost stays small because the recurrent input is binary, at 1.0M AC or 0.9~$\mu$J per frame.

With the standard patched input, the projection in the first layer accounts for 99~\% of the SNN energy, 50.7 of 51.2~$\mu$J per frame. The low-rank input layer with $r = 128$ therefore lowers the recurrent encoder from 52.1 to 6.5~$\mu$J per frame, a factor of eight, without loss in PER. The rank is not critical once the encoder is recurrent. Table~\ref{tab:rank} lists three ranks within 0.18 percentage points of each other, with no sign of the collapse that the feedforward rank-64 model shows, so $r = 64$ at 4.0~$\mu$J per frame remains an option if the energy budget requires it.

\begin{table}[t]
  \caption{Results of the bottleneck rank screening with and without recurrent connections.}
  \label{tab:rank}
  \centering
  \footnotesize
  \setlength{\tabcolsep}{7pt}
  \begin{tabular}{cccccc}
    \hline
    Rank $r$ & Rec. & MAC~$\downarrow$ & AC~$\downarrow$ & Energy~$\downarrow$ & PER~$\downarrow$ \\
     & & (M) & (M) & ($\mu$J) & (\%) \\
    \hline
    Std. & {\ding{55}} & 11.04 & 0.40 & 51.2 & 25.63 \\
    \hline
    \multirow{2}{*}{64} & {\ding{55}} & \multirow{2}{*}{0.59} & 0.47 & 3.1 & 40.93 \\
     & \checkmark & & 1.44 & 4.0 & 22.31 \\
    \multirow{2}{*}{128} & {\ding{55}} & \multirow{2}{*}{1.14} & 0.46 & 5.7 & 24.91 \\
     & \checkmark & & 1.43 & 6.6 & 22.19 \\
    \multirow{2}{*}{256} & {\ding{55}} & \multirow{2}{*}{2.26} & 0.46 & 10.8 & 24.83 \\
     & \checkmark & & 1.42 & 11.7 & 22.13 \\
    \hline
  \end{tabular}\\[3pt]
    \parbox{\columnwidth}{\footnotesize Rank $r$, bottleneck dimension of the low-rank input layer. Std., standard dense input without a bottleneck. Rec., recurrent spiking connections. All encoders have two layers of 1,536 LIF neurons and are trained for 5,000 steps with one seed. MAC and AC per 80~ms frame.}
\vspace{-6pt}
\end{table}

\subsection{Accuracy and Cost}
The proposed encoder runs at 6.5~$\mu$J per frame, 23 times less energy than the baseline GRU, and reaches 10.11~\% WER against 7.13~\% for that baseline decoded with our pipeline, which is close to the 6.32~\% of its benchmark submission. The LMs thus narrow the gap from 7.5 points of PER to 3.0 points of WER, which matters for an implant because the encoder runs inside the device and the rescoring runs outside, as would voice conversion to a target speaker~\cite{choi2023diffhiervc, choi2024dddmvc}. A phoneme error that the 3-gram LM and OPT resolve costs nothing at the sentence level, so the encoder carries a smaller accuracy burden than its PER suggests. A low-rank GRU of comparable energy is nevertheless more accurate at full precision.

\subsection{Low-Precision Weights}
An on-implant encoder, however, runs at the few bits per synapse that neuromorphic processors such as Loihi provide~\cite{davies2018loihi}.
Down to 4-bit weights both encoders lose at most 0.6 points.
With 3-bit weights the GRU loses 4.1 points against 1.1 for the proposed encoder, a difference larger than the 2.5-point gap at full precision, so the ordering reverses. The proposed encoder reaches 18.78~\% PER against 19.35~\%, and the ordering holds in all three seeds. The same ordering holds at the sentence level, where the WER rises by 1.1 points against 3.1 and the encoder reaches 11.23~\% against 12.31~\%.

The tolerance follows the encoder family rather than its size or its input layer, as Fig.~\ref{fig:quant} shows.
The loss is concentrated in the recurrent layers. Quantizing the layers after the shared down-projection, rather than the projection itself, accounts for most of it, 3.8 of the 4.1 points for the GRU against 0.8 of the 1.1 points for the proposed encoder. In the spiking encoder these layers propagate binary spikes, so a quantized weight acts only through the neurons that fire. In the GRU the error instead enters the hidden state and propagates through the recurrent updates, which likely causes the larger loss.

\subsection{Limitations and Future Directions}
Several limitations remain. First, the energy estimate relies on operation counts at 32-bit precision. It omits memory access, data movement and leakage, which can dominate on real hardware, so measurement on a neuromorphic processor is necessary~\cite{dampfhoffer2023snns}. The 6.5~$\mu$J estimate therefore does not reflect 3-bit weights. Second, the study covers a single participant, whereas BCI studies often evaluate many participants~\cite{jeong2022competition, ahn2023multiscale}. The baseline GRU is also trained for four times more steps than the spiking encoders, and SNN hyperparameters receive a more extensive sweep than GRU hyperparameters. Finally, the rank and the recurrent connections are selected on the validation set, on which all results are reported, as the test partition has no public labels.

\section{CONCLUSION}
This study proposes a spiking encoder for implantable speech BCIs that combines a low-rank input layer with recurrent spiking connections. The resulting encoder reaches 10.11~\% WER at 6.5~$\mu$J per frame, 23 times less energy than the baseline GRU. With 3-bit weights, the precision of low-power synaptic storage, it degrades about three times less than a recurrent encoder of comparable energy and becomes the more accurate of the two. This suggests that spiking encoders offer an advantage under both the energy and the weight precision available on an implant. Measurement on neuromorphic hardware is the next step toward an on-implant front end for fully implantable speech neuroprostheses.


\begin{thebibliography}{10}

\bibitem{moses2021neuroprosthesis}
D.~A. Moses \emph{et~al.}, ``Neuroprosthesis for decoding speech in a paralyzed
  person with anarthria,'' \emph{N. Engl. J. Med.}, vol. 385, no.~3, 2021, pp.
  217--227.

\bibitem{metzger2023high}
S.~L. Metzger \emph{et~al.}, ``A high-performance neuroprosthesis for speech
  decoding and avatar control,'' \emph{Nature}, vol. 620, no. 7976, 2023, pp.
  1037--1046.

\bibitem{wairagkar2025instantaneous}
M.~Wairagkar \emph{et~al.}, ``An instantaneous voice-synthesis
  neuroprosthesis,'' \emph{Nature}, vol. 644, no. 8075, 2025, pp. 145--152.

\bibitem{card2024accurate}
N.~S. Card \emph{et~al.}, ``An accurate and rapidly calibrating speech
  neuroprosthesis,'' \emph{N. Engl. J. Med.}, vol. 391, no.~7, 2024, pp.
  609--618.

\bibitem{lee2021decoding}
D.-Y. Lee, M.~Lee, and S.-W. Lee, ``Decoding imagined speech based on deep
  metric learning for intuitive {BCI} communication,'' \emph{IEEE Trans. Neural
  Syst. Rehabil. Eng.}, vol.~29, 2021, pp. 1363--1374.

\bibitem{lee2023voicereconstruction}
Y.-E. Lee, S.-H. Lee, S.-H. Kim, and S.-W. Lee, ``Towards voice reconstruction
  from {EEG} during imagined speech,'' in \emph{Proc. Ann. AAAI
  Conf. Artif. Intell.}, 2023, pp. 6030--6038.

\bibitem{willett2023high}
F.~R. Willett \emph{et~al.}, ``A high-performance speech neuroprosthesis,''
  \emph{Nature}, vol. 620, no. 7976, 2023, pp. 1031--1036.

\bibitem{cho2024emosphere}
D.-H. Cho, H.-S. Oh, S.-B. Kim, S.-H. Lee, and S.-W. Lee, ``{EmoSphere-TTS}:
  Emotional style and intensity modeling via spherical emotion vector for
  controllable emotional text-to-speech,'' in \emph{Proc.
  INTERSPEECH}, 2024, pp. 1810--1814.

\bibitem{cho2025emosphereplus}
D.-H. Cho, H.-S. Oh, S.-B. Kim, and S.-W. Lee, ``{EmoSphere++}:
  Emotion-controllable zero-shot text-to-speech via emotion-adaptive spherical
  vector,'' \emph{IEEE Trans. Affect. Comput.}, vol.~16, no.~3, 2025, pp.
  2365--2380.

\bibitem{simeral2021home}
J.~D. Simeral \emph{et~al.}, ``Home use of a percutaneous wireless
  intracortical brain-computer interface by individuals with tetraplegia,''
  \emph{IEEE Trans. Biomed. Eng.}, vol.~68, no.~7, 2021, pp. 2313--2325.

\bibitem{lee2025hierspeechpp}
S.-H. Lee, H.-Y. Choi, S.-B. Kim, and S.-W. Lee, ``{HierSpeech++}: Bridging the
  gap between semantic and acoustic representation of speech by hierarchical
  variational inference for zero-shot speech synthesis,'' \emph{IEEE Trans.
  Neural Netw. Learn. Syst.}, vol.~36, no.~10, 2025, pp. 18422--18436.

\bibitem{kim2021fregan}
J.-H. Kim, S.-H. Lee, J.-H. Lee, and S.-W. Lee, ``{Fre-GAN}: Adversarial
  frequency-consistent audio synthesis,'' in \emph{Proc.
  INTERSPEECH}, 2021, pp. 2197--2201.

\bibitem{hueber2024benchmarking}
P.~Hueber \emph{et~al.}, ``Benchmarking of hardware-efficient real-time neural
  decoding in brain-computer interfaces,'' \emph{Neuromorph. Comput. Eng.},
  vol.~4, no.~2, 2024, pp. 1--17.

\bibitem{davies2018loihi}
M.~Davies \emph{et~al.}, ``Loihi: A neuromorphic manycore processor with
  on-chip learning,'' \emph{IEEE Micro}, vol.~38, no.~1, 2018, pp. 82--99.

\bibitem{roy2019towards}
K.~Roy, A.~Jaiswal, and P.~Panda, ``Towards spike-based machine intelligence
  with neuromorphic computing,'' \emph{Nature}, vol. 575, no. 7784, 2019, pp.
  607--617.

\bibitem{yik2025neurobench}
J.~Yik \emph{et~al.}, ``The {NeuroBench} framework for benchmarking
  neuromorphic computing algorithms and systems,'' \emph{Nat. Commun.},
  vol.~16, no.~1, 2025, pp. 1--24.

\bibitem{bellec2018long}
G.~Bellec, D.~Salaj, A.~Subramoney, R.~Legenstein, and W.~Maass, ``Long
  short-term memory and learning-to-learn in networks of spiking neurons,'' in
  \emph{Proc. Adv. Neural Inf. Process. Syst.}, 2018, pp.
  787--797.

\bibitem{zhang2022opt}
S.~Zhang \emph{et~al.}, ``{OPT}: Open pre-trained transformer language
  models,'' \emph{arXiv preprint arXiv:2205.01068}, 2022, pp. 1--30.

\bibitem{zhao2020diagnosis}
F.~Zhao, Z.~Chen, I.~Rekik, S.-W. Lee, and D.~Shen, ``Diagnosis of autism
  spectrum disorder using central-moment features from low- and high-order
  dynamic resting-state functional connectivity networks,'' \emph{Front.
  Neurosci.}, vol.~14, 2020, pp. 1--15.

\bibitem{graves2006connectionist}
A.~Graves, S.~Fern{\'a}ndez, F.~Gomez, and J.~Schmidhuber, ``Connectionist
  temporal classification: Labelling unsegmented sequence data with recurrent
  neural networks,'' in \emph{Proc. Int. Conf. Mach. Learn.},
  2006, pp. 369--376.

\bibitem{lee2022hierspeech}
S.-H. Lee, S.-B. Kim, J.-H. Lee, E.~Song, M.-J. Hwang, and S.-W. Lee,
  ``{HierSpeech}: Bridging the gap between text and speech by hierarchical
  variational inference using self-supervised representations for speech
  synthesis,'' in \emph{Proc. Adv. Neural Inf. Process. Syst.},
  2022, pp. 16624--16636.

\bibitem{neftci2019surrogate}
E.~O. Neftci, H.~Mostafa, and F.~Zenke, ``Surrogate gradient learning in
  spiking neural networks: Bringing the power of gradient-based optimization to
  spiking neural networks,'' \emph{IEEE Signal Process. Mag.}, vol.~36, no.~6,
  2019, pp. 51--63.

\bibitem{fang2023spikingjelly}
W.~Fang \emph{et~al.}, ``{SpikingJelly}: An open-source machine learning
  infrastructure platform for spike-based intelligence,'' \emph{Sci. Adv.},
  vol.~9, no.~40, 2023, pp. 1--19.

\bibitem{lee2006gesture}
S.-W. Lee, ``Automatic gesture recognition for intelligent human-robot
  interaction,'' in \emph{Proc. 7th Int. Conf. Autom. Face
  Gesture Recognit.}, 2006, pp. 645--650.

\bibitem{yu2019weighted}
R.~Yu, L.~Qiao, M.~Chen, S.-W. Lee, X.~Fei, and D.~Shen, ``Weighted graph
  regularized sparse brain network construction for {MCI} identification,''
  \emph{Pattern Recognit.}, vol.~90, 2019, pp. 220--231.

\bibitem{horowitz20141}
M.~Horowitz, ``Computing's energy problem (and what we can do about it),'' in
  \emph{Proc. IEEE Int. Solid-State Circuits Conf.}, 2014, pp.
  10--14.

\bibitem{jacob2018quantization}
B.~Jacob \emph{et~al.}, ``Quantization and training of neural networks for
  efficient integer-arithmetic-only inference,'' in \emph{Proc.
  IEEE/CVF Conf. Comput. Vis. Pattern Recognit.}, 2018, pp. 2704--2713.

\bibitem{choi2023diffhiervc}
H.-Y. Choi, S.-H. Lee, and S.-W. Lee, ``{Diff-HierVC}: Diffusion-based
  hierarchical voice conversion with robust pitch generation and masked prior
  for zero-shot speaker adaptation,'' in \emph{Proc.
  INTERSPEECH}, 2023, pp. 2283--2287.

\bibitem{choi2024dddmvc}
H.-Y. Choi, S.-H. Lee, and S.-W. Lee, ``{DDDM-VC}: Decoupled denoising
  diffusion models with disentangled representation and prior mixup for
  verified robust voice conversion,'' in \emph{Proc. Ann. AAAI
  Conf. Artif. Intell.}, 2024, pp. 17862--17870.

\bibitem{dampfhoffer2023snns}
M.~Dampfhoffer, T.~Mesquida, A.~Valentian, and L.~Anghel, ``Are {SNNs} really
  more energy-efficient than {ANNs}? {An} in-depth hardware-aware study,''
  \emph{IEEE Trans. Emerg. Top. Comput. Intell.}, vol.~7, no.~3, 2023, pp.
  731--741.

\bibitem{jeong2022competition}
J.-H. Jeong \emph{et~al.}, ``2020 international brain--computer interface
  competition: {A} review,'' \emph{Front. Hum. Neurosci.}, vol.~16, 2022, pp.
  1--23.

\bibitem{ahn2023multiscale}
H.-J. Ahn, D.-H. Lee, J.-H. Jeong, and S.-W. Lee, ``Multiscale convolutional
  transformer for {EEG} classification of mental imagery in different
  modalities,'' \emph{IEEE Trans. Neural Syst. Rehabil. Eng.}, vol.~31, 2023,
  pp. 646--656.

\end{thebibliography}
\end{document}